\documentclass[letterpaper,journal]{IEEEtran}

\usepackage{graphicx}
\ifCLASSINFOpdf
  \graphicspath{{../pdf/}{../jpeg/}}
  \DeclareGraphicsExtensions{.pdf,.jpeg,.png}
\else
  \graphicspath{{../eps/}}
  \DeclareGraphicsExtensions{.eps}
\fi

\usepackage{cite}  
\usepackage{amsmath}  
 
\usepackage{array}   

\ifCLASSOPTIONcompsoc
 \usepackage[caption=false,font=normalsize,labelfont=sf,textfont=sf]{subfig}
\else
 \usepackage[caption=false,font=footnotesize]{subfig}
\fi

\usepackage{fixltx2e}

\ifCLASSOPTIONcaptionsoff
 \usepackage[nomarkers]{endfloat}
\let\MYoriglatexcaption\caption
\renewcommand{\caption}[2][\relax]{\MYoriglatexcaption[#2]{#2}}
\fi

\usepackage{url}  

\usepackage{amsmath}   
\usepackage{amssymb}  
\usepackage[ruled,linesnumbered]{algorithm2e}  
\usepackage{adjustbox}
\usepackage{booktabs}
\usepackage{multirow}
\usepackage{etoolbox}

\newcommand{\result}[2]{#1{\footnotesize$\pm$#2}}

\newcommand{\bestresult}[2]{%
    \textbf{#1{\footnotesize\boldmath$\pm$#2}}}

\newcommand{\secondresult}[2]{%
    \underline{#1{\footnotesize$\pm$#2}}}

\begin{document}
\title{Spherical Prototype-Guided Graph Clustering with Hard-Node Awareness}



\author{Jimei Li,
        Faqiang Zeng,
        Qianqian Yang,~\IEEEmembership{Member,~IEEE},
        Qifa Yan\textsuperscript{*},
        and Xiaohu Tang
\thanks{Jimei Li, Qifa Yan and Xiaohu Tang are with the School of Information Science and Technology, Southwest Jiaotong University, Chengdu 611756, China, and also with the Information Coding and Transmission Key Laboratory of Sichuan Province, CSNMT Int. Coop. Res. Centre (MoST), Southwest Jiaotong University, Chengdu 611756, China (e-mail: aiqianljm@163.cn, qifayan@swjtu.edu.cn, xhutang@swjtu.edu.cn.)}

\thanks{Faqiang Zeng is with the School of Computer Science and Technology, Hainan University, Haikou 570228, China (e-mail: huahuazfq@163.com).}

\thanks{Qianqian Yang is with the College of Information Science and Electronic Engineering, Zhejiang University, Hangzhou 310027, China (e-mail: qianqianyang20@zju.edu.cn).}

\thanks{*Corresponding author.}
}




\maketitle

\begin{abstract}

Deep graph clustering aims to partition attributed graphs into semantically meaningful clusters without supervision. Real-world graphs contain many hard nodes whose cluster assignments are ambiguous near cluster boundaries within a single view or unstable across views. Existing methods often use similarity or confidence to guide hard-node weighting or augmentation, with limited distinction between boundary ambiguity and cross-view instability. We propose SPHA, a spherical prototype-guided, hard-node-aware graph clustering method. SPHA uses cluster prototypes on the unit hypersphere as a shared geometric reference. It quantifies boundary ambiguity by the difference between a node’s angular distances to its two nearest prototypes and measures cross-view assignment instability using the Jensen–Shannon divergence between the node’s soft assignment distributions in the two views. SPHA dynamically adjusts attribute perturbations based on boundary ambiguity and high-confidence cross-view assignment conflicts and refines hard-node representations through prototype-assisted attention. It also incorporates prototype-induced soft co-clustering relations into the contrastive objective as an auxiliary positive term and downweights auxiliary relations involving nodes with unstable assignments across views. Experiments on six real-world datasets show that SPHA achieves the best results in most dataset–metric comparisons.
\end{abstract}

\begin{IEEEkeywords}
Graph clustering; spherical prototypes; hard-node awareness; adaptive attribute augmentation; cross-view stability.
\end{IEEEkeywords}

\IEEEpeerreviewmaketitle

\section{Introduction}

\IEEEPARstart{G}{raph-structured} data are common in social, citation, transportation, and product co-purchase networks \cite{zhang2019graph}. Node attributes and graph topology jointly characterize node semantics \cite{kipf2017semi}. Graph clustering uses both sources of information to partition nodes into semantically coherent clusters without using node labels during training \cite{q11278798}. It supports applications such as community discovery, exploratory analysis, and information retrieval \cite{schaeffer2007graph}.

Deep graph clustering learns representations by jointly modeling node attributes and graph topology\cite{bo2020structural, wang2019attributed, liu2022deep}. Contrastive methods obtain self-supervised signals through view construction and sample relations \cite{zhu2021graph}, \cite{yang2023cluster}, while hard sample mining directs learning toward nodes or pairs that are difficult to distinguish \cite{liu2023hard, zhu2025contrastive, zhou2026multiscale}. These approaches improve clustering representations, yet identifying what makes a node difficult to assign and choosing how to handle it remain challenging in the absence of labels.

We focus on two forms of node difficulty that can overlap. Boundary ambiguity arises when a node lies close to multiple competing clusters within a view. Strong attribute perturbations may make these clusters harder to distinguish, and a fused representation may obscure ambiguity present in one of the views. Cross-view instability arises when a node’s soft cluster assignments vary across views. Comparing predicted cluster labels alone can miss substantial differences between the underlying assignment distributions even when the predicted labels agree.

These two forms of difficulty affect different stages of graph clustering. Boundary ambiguity motivates adjusting attribute perturbations and refining the representations of nodes near competing clusters. Cross-view instability affects the reliability of auxiliary supervision. For example, two nodes may appear to belong to the same cluster in the fused representation even when one node’s soft assignment varies substantially across views. Downweighting such auxiliary pairs can reduce the influence of uncertain assignments on representation learning.

We therefore propose SPHA, a spherical prototype-guided, hard-node-aware graph clustering method. SPHA normalizes node representations and cluster prototypes to unit length and uses the prototypes as a shared cluster-level reference across views. It characterizes boundary ambiguity by the difference between a node’s angular distances to its two nearest prototypes and measures cross-view instability using the Jensen–Shannon divergence between its soft assignments in the two views. The main contributions are as follows.

\begin{itemize}
    \item We propose SPHA, a spherical prototype-guided, hard-node-aware graph clustering framework. Using shared spherical prototypes, SPHA measures boundary ambiguity by the gap between a node’s angular distances to its two nearest prototypes and cross-view instability by differences between its soft assignments.

    \item We design dynamic attribute augmentation and selective representation refinement. SPHA adjusts perturbations based on boundary ambiguity in the fused representation and high-confidence cross-view conflicts. It selects difficult nodes using the smaller angular gap across views and refines them through prototype-assisted attention.

    \item We propose cross-view instability-aware auxiliary soft positive relation learning. Prototype-induced soft co-clustering relations guide same-node cross-view alignment at the cluster level. Relations involving nodes with unstable assignments across views receive lower weights.
\end{itemize}

Comparative and ablation experiments on six real-world attributed graphs assess SPHA’s performance and the contribution of each component.

\section{Related Work}

\subsection{Deep Graph Clustering}

Deep graph clustering requires jointly exploiting node attributes and graph topology while learning representations suited to clustering. Toward this goal, early studies primarily used reconstruction constraints to preserve graph information and incorporated clustering objectives to make representations more relevant to cluster assignments. GATE\cite{salehi2020graph} reconstructs node attributes and graph structure through attention-based encoding, while DAEGC\cite{wang2019attributed} jointly optimizes structural reconstruction and self-training-based clustering, allowing latent cluster structure to guide node representations. SDCN\cite{bo2020structural} integrates autoencoder and graph convolutional representations through interlayer information transfer, strengthening interactions between attribute and structural information. Beyond information fusion, representation redundancy and collapse can also impair clustering performance; DCRN\cite{liu2022deep} addresses these issues by reducing correlations at both the sample and feature levels. Recent studies further explore the integration of structure learning and clustering objectives: VGMGC\cite{chen2025variational} extracts multiview consensus information using variational graph generators, while DCGC\cite{ning2026deep} develops a non-GNN encoding and self-supervised clustering framework from a graph-cut perspective. Together, these methods advance the joint optimization of representation learning and cluster assignments through information preservation, representation constraints, and objective design.

\subsection{Graph Data Augmentation and Contrastive Learning}

Graph contrastive learning derives self-supervised signals from relationships across views. Its effectiveness depends on both view diversity and the preservation of useful semantic information after augmentation. For view construction, GraphCL\cite{you2020graph} investigates various augmentation strategies and their combinations, GCA\cite{zhu2021graph} adjusts perturbations according to structural and attribute importance, and JOAO\cite{you2021graph} further reduces reliance on manually designed augmentations through automated selection. Rather than directly perturbing the input, MVGRL\cite{hassani2020contrastive} exploits structural and diffusion views to provide complementary information. For clustering tasks, view consistency must also align with latent cluster structure, motivating the incorporation of clustering information into contrastive relation construction. SCAGC\cite{xia2023self} uses pseudo-labels to coordinate representation learning and cluster assignments, CCGC\cite{yang2023cluster} extracts guidance from high-confidence clustering results, and MAGI\cite{liu2024revisiting} incorporates modularity maximization into the contrastive objective to organize learning signals around community structure. These studies suggest that augmentation strategies and relation design should jointly account for information preservation and clustering semantics, preventing input perturbations or inappropriate sample associations from weakening representation discriminability.

\subsection{Spherical Representations and Prototype Clustering}

The representation space and distance metric jointly determine how sample relationships are characterized. For normalized representations, vector magnitudes no longer affect comparisons, making directional differences the primary basis for measuring proximity. Banerjee et al. studied directional data clustering using mixtures of von Mises–Fisher distributions, providing a probabilistic foundation for modeling clusters on the unit hypersphere and connecting spherical K-means to this framework\cite{banerjee2005clustering}. Wang and Isola analyzed the relationship between normalized representations and contrastive objectives through alignment and uniformity\cite{wang2020understanding}, showing that both local proximity and the global distribution in spherical space are relevant to representation quality. In this space, normalized cluster centers can serve as cluster-level directional references: a node’s angular distance to a prototype measures its proximity, while its relative angles to multiple prototypes further reveal competition among candidate clusters. Spherical modeling thus provides a unified basis for similarity comparisons and supports characterizing node ambiguity through geometric relationships among competing clusters.

\subsection{Hard Sample Mining in Deep Graph Clustering}

Hard samples can provide valuable discriminative information, but without labels, high similarity or greater training difficulty may also arise from unreliable relations. Hard sample mining must therefore emphasize informative samples while limiting misleading supervision. GDCL\cite{zhao2021graph} uses clustering information to reduce false negatives, while ProGCL\cite{xia2022progcl} further evaluates the reliability of hard negatives to avoid incorrectly pushing apart nodes from the same class. HSAN\cite{liu2023hard} extends this focus to both hard positives and hard negatives, dynamically weighting them based on attribute and structural similarities. Subsequent methods include MHGC\cite{ren2025mhgc}, which combines confidence estimation with multiscale information for hard sample mining; HBSAN\cite{zhu2025contrastive}, which focuses on hard boundary samples and their weight adjustment; and MSCH\cite{zhou2026multiscale}, which strengthens training through cluster-aware pseudo-labels and multiscale contrastive learning. These methods improve learning from hard samples through relation correction, sample weighting, and context utilization. We further examine two forms of node difficulty: boundary ambiguity and cross-view instability. Using shared spherical prototypes as a reference, we incorporate the corresponding information into attribute augmentation, representation refinement, and auxiliary relation adjustment, allowing each learning stage to operate on information suited to its objective.


\begin{figure*}[t]
    \centering
    \includegraphics[width=\textwidth]{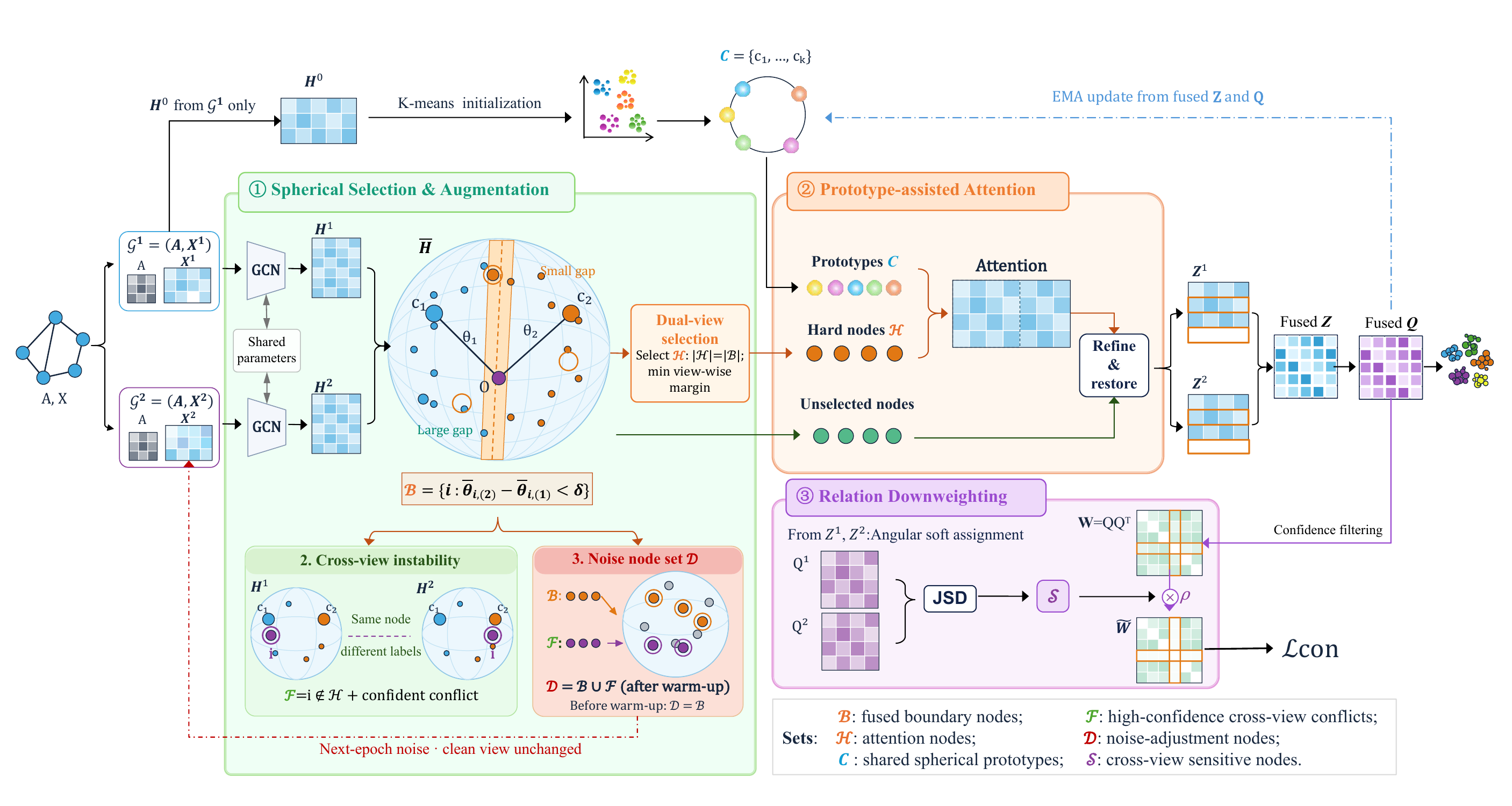}
    \caption{Overview of the SPHA framework, including spherical prototype-based node selection and attribute augmentation, prototype-assisted attention, and auxiliary relation downweighting.}
    \label{fig:model}
\end{figure*}


\section{Method}

In this section, we present SPHA, a spherical prototype-guided, hard-node-aware graph clustering method. Fig. \ref{fig:model} illustrates the overall framework. SPHA uses spherical prototypes as a shared cluster-level reference and leverages node representations from two views to adjust attribute perturbations, refine hard-node representations, and downweight auxiliary relations involving nodes with unstable assignments across views.

\subsection{Notation and Problem Definition}

Let \(\mathcal{G}=(\mathcal{V},\mathcal{E},\mathbf{X})\) be an attributed graph with \(N\) nodes, where \(\mathcal{V}=\{v_i\}_{i=1}^{N}\) is the node set, \(\mathcal{E}\) is the edge set, and \(\mathbf{X}\in\mathbb{R}^{N\times F}\) is the attribute matrix with \(F\) features per node. The graph structure is represented by the adjacency matrix \(\mathbf{A}\in\mathbb{R}^{N\times N}\), where \(A_{ij}=1\) if nodes \(v_i\) and \(v_j\) are connected and \(A_{ij}=0\) otherwise. Given a target number of clusters \(K\), graph clustering aims to partition the nodes into \(K\) clusters while optimizing the model parameters without using node labels.

Let \(\mathbf{H}^{(0)}\in\mathbb{R}^{N\times d}\) denote the initial GCN representation obtained from the first view \(\mathcal{G}^{(1)}\) before training. During training, the shared encoder produces node representations \(\mathbf{H}^{(1)},\mathbf{H}^{(2)}\in\mathbb{R}^{N\times d}\) for the two views. Their selectively refined representations are denoted by \(\mathbf{Z}^{(1)},\mathbf{Z}^{(2)}\in\mathbb{R}^{N\times d}\), where \(d\) is the embedding dimension. Let \(\mathbf{Z}\) denote the fused representation after refinement and \(\mathbf{Q}\in\mathbb{R}^{N\times K}\) its soft assignment matrix. The two views share a spherical prototype matrix \(\mathbf{C}=[\mathbf{u}_1,\ldots,\mathbf{u}_K]^\top\in\mathbb{R}^{K\times d}\), where \(\mathbf{u}_k\) is the unit-norm prototype of the \(k\)-th cluster. In what follows, \(\operatorname{Norm}(\cdot)\) denotes \(\ell_2\) normalization of a vector or row-wise \(\ell_2\) normalization of a matrix. We omit the training epoch index for clarity. Table \ref{tab:notation} summarizes the main notation.

\begin{table}[t]
\centering
\caption{Notation summary.}
\label{tab:notation}
\begin{tabular}{lcc}
\hline
Notation & 	Meaning \\
\hline
\(N,K\) & \(N,K\)	Number of nodes and target clusters\\
\(X,X_{\mathrm f}\) & Original and preprocessed attribute matrices\\
\(A\) & \(A\)	Adjacency matrix \\
\(X^{(1)},X^{(2)}\) & First and second attribute views \\
\(H^{(1)},H^{(2)}\) & Dual-view GCN embeddings\\
\(\bar H\) & \(\bar H\)	Fused embedding before attention refinement \\
\(Z^{(1)},Z^{(2)}\) &	Refined view embeddings \\
\(Z\) &	Fused embedding after attention refinement \\
\(C\) & Spherical prototype matrix\\
\(\mathcal B\) & Fused boundary-node set\\
\(\mathcal H\) &	Selected attention-node set\\
\(\mathcal F\) &	High-confidence cross-view conflict set\\
\(\mathcal D\) &	Noise-adjustment set\\
\(\mathcal S\) &	Cross-view sensitive-node set\\
\(Q^{(1)},Q^{(2)}\) &	View-specific soft assignments\\
\(Q\) &	Soft assignments from the fused embedding\\
\(W,\widetilde W\) &	Auxiliary relation matrices before and after downweighting\\
\hline
\end{tabular}
\end{table}

\subsection{Dual-View Encoding and Spherical Prototype Modeling}

Dual-view learning derives self-supervised signals by representing the same node under different input conditions. However, fixed-strength attribute perturbations cannot adapt as node assignments evolve during training and can make boundary nodes harder to distinguish. We therefore construct a clean view and a perturbed view that share the same graph structure. Spherical prototypes provide a cluster-level reference for subsequent dynamic augmentation and hard-node processing.

Depending on the dataset’s preprocessing settings, the filtering input \(\mathbf{X}_{\mathrm{in}}\) consists of either the original node attributes or the attributes obtained after dimensionality reduction by principal component analysis (PCA). Let \(\mathbf{A}_0\) denote the adjacency matrix after removing existing self-loops. We set \(\mathbf{A}_p=\mathbf{A}_0+\mathbf{I}\) and denote its degree matrix by \(\mathbf{D}_p\). The symmetrically normalized adjacency matrix is \(\widehat{\mathbf{A}}_p=\mathbf{D}_p^{-1/2}\mathbf{A}_p\mathbf{D}_p^{-1/2}\), and the corresponding normalized Laplacian is \(\mathbf{L}_p=\mathbf{I}-\widehat{\mathbf{A}}_p\). Applying \(t\) steps of Laplacian filtering to \(\mathbf{X}_{\mathrm{in}}\) yields \(\mathbf{X}_f=(\mathbf{I}-\mathbf{L}_p)^t\mathbf{X}_{\mathrm{in}}=(\widehat{\mathbf{A}}_p)^t\mathbf{X}_{\mathrm{in}}\). Section IV-B2 details the preprocessing settings for each dataset. We set \(\mathbf{X}^{(1)}=\mathbf{X}_f\) and generate the second view’s attribute matrix \(\mathbf{X}^{(2)}\) by adding Gaussian noise.

\[\mathbf{X}^{(2)}=\mathbf{X}^{(1)}+\boldsymbol{\varepsilon},\qquad
\boldsymbol{\varepsilon}_i\sim\mathcal{N}(\mathbf{0},\sigma_i^2\mathbf{I}_F).
\tag{1}\label{eq:1}\]

Here, \(\boldsymbol{\varepsilon}\in\mathbb{R}^{N\times F}\) is the noise matrix, \(\boldsymbol{\varepsilon}_i\) is its \(i\)-th row, and \(\sigma_i^2\) controls the perturbation strength for node \(i\). The two views share the adjacency matrix \(\mathbf{A}\) and are defined as

\[\mathcal{G}^{(1)}=(\mathbf{A},\mathbf{X}^{(1)}),\qquad\mathcal{G}^{(2)}=(\mathbf{A},\mathbf{X}^{(2)}).
\tag{2}\label{eq:2}\]

Holding the graph topology fixed allows the model to learn node relationships under both clean and perturbed attribute conditions. A shared encoder \(f_\theta\) maps the two views into the same embedding space, yielding the node representations

\[\mathbf{H}^{(v)}=f_\theta(\mathbf{A},\mathbf{X}^{(v)}),\qquad v\in\{1,2\}.
\tag{3}\label{eq:3}\]

The encoder consists of a graph convolution\cite{kipf2017semi}, a nonlinear activation, and a linear projection. The graph convolution aggregates neighborhood information, and the linear projection maps the resulting features to \(d\)-dimensional embeddings, which are then normalized row-wise.

\[\mathbf{H}^{(v)}=\operatorname{Norm}\!\left(
\sigma\!\left(\mathbf{A}\mathbf{X}^{(v)}\mathbf{W}_g\right)\mathbf{W}_p
\right),\qquad\left\|\mathbf{H}^{(v)}_i\right\|_2=1.
\tag{4}\label{eq:4}\]

Here, \(\mathbf{W}_g\) and \(\mathbf{W}_p\) are weight matrices, \(\sigma(\cdot)\) is an activation function, and \(\operatorname{Norm}(\cdot)\) denotes row-wise \(\ell_2\) normalization. Sharing the encoder parameters ensures consistent encoding across the two views. Normalization places the node embeddings on the unit hypersphere so that subsequent comparisons depend on their directions.

Pairwise node similarities capture local relationships. Cluster prototypes provide a shared cluster-level reference for assessing how strongly a node aligns with each cluster. Each prototype represents the embedding direction of a cluster, and a node’s position relative to the prototypes indicates both its affinity for individual clusters and the degree of competition among them. The same prototypes are used to identify boundary nodes, refine hard-node embeddings, and construct auxiliary relations.

As shown in  Fig. \ref{fig:model}, before training, we cluster the initial GCN embeddings \(\mathbf{H}^{(0)}\) of the first view \(\mathcal{G}^{(1)}\) using \(K\)-means with \(K\)-means++ initialization to obtain \(K\) cluster centers \(\{\boldsymbol{\mu}_k\}_{k=1}^{K}\). We apply \(\ell_2\) normalization to each center to obtain the initial spherical prototypes shared by both views.

\[\mathbf{u}_k=\frac{\boldsymbol{\mu}_k}{\|\boldsymbol{\mu}_k\|_2},\qquad k=1,\ldots,K.
\tag{5}\label{eq:5}\]

Let \(\mathbf{y}_i\) denote the normalized embedding of node \(i\), with \(\|\mathbf{y}_i\|_2=\|\mathbf{u}_k\|_2=1\). The angular distance from node \(i\) to prototype \(k\) is defined as

\[\theta_{ik}(\mathbf{y}_i)=\arccos\!\left(
\operatorname{clip}\!\left(\mathbf{y}_i^\top\mathbf{u}_k,\,-1+10^{-7},\,1-10^{-7}
\right)\right).
\tag{6}\label{eq:6}\]

Before evaluating the arccosine, we clip the inner product to \([-1+10^{-7},\,1-10^{-7}]\) to prevent floating-point rounding from producing an out-of-domain input. A smaller angular distance indicates closer alignment between the node embedding and the prototype. Applying softmax to the temperature-scaled negative angular distances gives the probability of assigning node \(i\) to cluster \(k\).

\[q_{ik}(\mathbf{y}_i)=\frac{\exp\!\left(-\theta_{ik}(\mathbf{y}_i)/T_p\right)}
{\displaystyle\sum_{\ell=1}^{K}\exp\!\left(-\theta_{i\ell}(\mathbf{y}_i)/T_p\right)}.
\tag{7}\label{eq:7}\]

Here, \(T_p>0\) is the prototype assignment temperature. The resulting soft assignments capture each node’s relative affinity for all clusters and are used to estimate assignment confidence and compare assignments across views.

\subsection{Boundary- and Conflict-Aware Dynamic Attribute Augmentation}

To mitigate the effects of attribute perturbations on boundary nodes and nodes with conflicting assignments, we identify these nodes using angular margins in the fused embedding and assignment disagreements across views. We then dynamically update the noise grouping for the next training epoch.

We first fuse the embeddings produced by the shared GCN for the two views.

\[\mathbf{H}=\operatorname{Norm}\!\left(\alpha\mathbf{H}^{(1)}+(1-\alpha)\mathbf{H}^{(2)}\right).
\tag{8}\label{eq:8}\]

Here, \(\alpha\) is a learnable view fusion coefficient initialized to 0.5 and updated through backpropagation. For each node \(i\), we compute the angular distances from its fused embedding to all spherical prototypes. Let \(\bar{\theta}_{i,(1)}\) and \(\bar{\theta}_{i,(2)}\) denote the angular distances to the nearest and second-nearest prototypes, respectively. The assignment margin for node \(i\) is defined as

\[b_i=\bar{\theta}_{i,(2)}-\bar{\theta}_{i,(1)}.
\tag{9}\label{eq:9}\]

A smaller margin indicates that the node is nearly equally close to the two competing prototypes and thus has a more ambiguous cluster assignment. We use this margin to define the boundary-node set \(\mathcal{B}\) in the fused embedding.

\[\mathcal{B}=\{i:b_i<\delta\}.
\tag{10}\label{eq:10}\]

Here, \(\delta\) is the angular margin threshold. The set \(\mathcal{B}\) is used for noise grouping and determines how many nodes undergo attention refinement. As described in Section \ref{subsection:3-D}, nodes are reranked using the angular margins computed separately in the two views to form the attention set \(\mathcal{H}\). The two sets have equal cardinality, \(|\mathcal{H}|=|\mathcal{B}|\), and may contain different nodes.

View fusion can obscure assignment disagreements, so the boundary criterion in Eq. (\ref{eq:10}) may miss some nodes with conflicting assignments. Among nodes outside \(\mathcal{H}\), we therefore identify those assigned with high confidence in both views whose predicted clusters differ. Specifically, we apply the angular-distance-based soft assignment function in Eq. (\ref{eq:7}) to the GCN embeddings \(\mathbf{H}^{(1)}\) and \(\mathbf{H}^{(2)}\) separately. This gives the probability that node \(i\) is assigned to cluster \(k\) in view \(v\), expressed as follows.

\[q_{ik}^{(v)}=q_k\!\left(\mathbf{h}_i^{(v)}\right),\qquad v\in\{1,2\}.
\tag{11}\label{eq:11}\]

The high-confidence cross-view conflict set is defined as

\[\begin{aligned}\mathcal{F}=\Big\{ i\in\mathcal{V}\setminus\mathcal{H}: \;&
\arg\max_k q_{ik}^{(1)}\neq \arg\max_k q_{ik}^{(2)},\\
&\min_{v\in\{1,2\}}\max_k q_{ik}^{(v)}\geq c \Big\}.\end{aligned}
\tag{12}\label{eq:12}\]

Here, \(\mathcal{H}\) is the set of nodes selected for attention refinement, as defined in Section \ref{subsection:3-D}, and \(c\) is the confidence threshold shared by both views. This criterion selects nodes outside \(\mathcal{H}\) whose predicted clusters differ despite high assignment confidence in both views. It treats the two predictions symmetrically. We apply weaker perturbations to these nodes to limit further disruption to their cluster assignments.

To reduce the effect of assignment fluctuations early in training, we adjust the noise using only the boundary-node set \(\mathcal{B}\) for the first 30 epochs and enable cross-view conflict feedback thereafter. The noise-adjustment set is defined as

\[\mathcal{D}=\begin{cases}\mathcal{B}, & \text{before conflict feedback is enabled},\\
\mathcal{B}\cup\mathcal{F}, & \text{after conflict feedback is enabled}.\end{cases}
\tag{13}\label{eq:13}\]

Using the current set \(\mathcal{D}\), we generate perturbed attributes for the next training epoch as follows.

\[\mathbf{x}_i^{(2)}=\mathbf{x}_i^{(1)}+\sigma_i\boldsymbol{\varepsilon}_i,
\qquad\boldsymbol{\varepsilon}_i\sim\mathcal{N}(\mathbf{0},\mathbf{I}).
\tag{14}\label{eq:14}\]

\[\sigma_i=\begin{cases}\sigma_h, & i\in\mathcal{D},\\
\sigma_s, & i\notin\mathcal{D},\end{cases}\qquad \sigma_h<\sigma_s.
\tag{15}\label{eq:15}\]

Here, \(\sigma_h\) and \(\sigma_s\) are the noise standard deviations for nodes inside and outside \(\mathcal{D}\), respectively. The attribute matrix \(\mathbf{X}^{(1)}\) of the first view \(\mathcal{G}^{(1)}\) remains fixed throughout training. At each epoch, we regenerate the attributes of the second view \(\mathcal{G}^{(2)}\) by adding freshly sampled noise to \(\mathbf{X}^{(1)}\). In the initial epoch, before \(\mathcal{D}\) is available, all nodes use \(\sigma_s\).

The two noise levels are fixed, and nodes can switch between them as their cluster assignments evolve. Updating the groups based on boundary and conflict information from the current epoch gives nodes with ambiguous or conflicting assignments weaker perturbations in the next epoch, while the remaining nodes receive the standard perturbation.

\subsection{Dual-View Ambiguity-Aware Prototype-Assisted Representation Refinement}
\label{subsection:3-D}

Fusing the two views can obscure assignment ambiguity within either view. We therefore compute angular distances from node embeddings to the spherical prototypes separately in \(\mathbf{H}^{(1)}\) and \(\mathbf{H}^{(2)}\). For node \(i\) in view \(v\), the assignment margin is the difference between the angular distances to its second-nearest and nearest prototypes.

\[m_i^{(v)}=\theta_{i,(2)}^{(v)}-\theta_{i,(1)}^{(v)},\qquad v\in\{1,2\}.
\tag{16}\label{eq:16}\]

A smaller margin indicates greater ambiguity between the two competing clusters. To prioritize nodes with ambiguous assignments in at least one view, we rank each node by the smaller of its two view-specific margins.

\[r_i=\min\!\left(m_i^{(1)},m_i^{(2)}\right).
\tag{17}\label{eq:17}\]

We set the refinement budget to \(M=|\mathcal{B}|\), the size of the boundary-node set in the fused embedding, and select the \(M\) nodes with the smallest scores to form the attention set \(\mathcal{H}\).

\[\mathcal{H}=\operatorname{Bottom}_{M}\!\left(\{r_i\}_{i=1}^{N}\right).
\tag{18}\label{eq:18}\]

Here, \(\operatorname{Bottom}_{M}\) returns the indices of the \(M\) nodes with the smallest scores. Both views use the same selected indices and refine their embeddings separately. The sets \(\mathcal{H}\) and \(\mathcal{B}\) have the same cardinality and may contain different nodes. Membership in \(\mathcal{H}\) is determined by the ranking of the view-specific margins in Eq. (\ref{eq:17}), while membership in \(\mathcal{B}\) is determined by the threshold on the fused margin in Eq. (\ref{eq:10}).

We refine the selected nodes using a single layer of prototype-assisted attention based on scaled dot-product attention\cite{vaswani2017attention}, with parameters shared across both views. In each view, we concatenate the selected hard-node embeddings with all spherical prototypes along the row dimension to form the attention context \(\mathbf{U}^{(v)}\).

\[\mathbf{U}^{(v)}=\begin{bmatrix}\mathbf{H}_{\mathcal{H}}^{(v)}\\
\mathbf{C}\end{bmatrix}.
\tag{19}\label{eq:19}\]

Here, \(\mathbf{H}_{\mathcal{H}}^{(v)}\) contains the embeddings of the selected hard nodes in view \(v\), and \(\mathbf{C}\) is the spherical prototype matrix. Each selected node can attend to other selected nodes and use the prototypes as cluster-level directional references. The prototypes serve as context, with gradients from the attention branch stopped at \(\mathbf{C}\). The module outputs refined embeddings only for the selected nodes.

Hard nodes and spherical prototypes provide complementary references. The hard-node embeddings preserve relationships among the selected nodes, while the prototypes capture the overall embedding direction of each cluster. Including all prototypes in the attention context lets each node compare multiple candidate clusters without committing to its current predicted cluster. Selective refinement focuses additional information aggregation on nodes with ambiguous assignments and preserves the original embeddings of the remaining nodes.

We define node difficulty in each view using its soft assignments.

\[\eta_i^{(v)}=1-\max_k q_{ik}\!\left(\mathbf{h}_i^{(v)}\right).
\tag{20}\label{eq:20}\]

For each view, we apply min–max normalization across all nodes to obtain \(\widetilde{\eta}_i^{(v)}\). These scores modulate information aggregation for the selected hard nodes. The prototypes enter the attention context at their original scale. We write the refinement as

\[\mathbf{T}^{(v)}=\operatorname{Attn}_{\phi}\!\left(\mathbf{H}_{\mathcal{H}}^{(v)};
\mathbf{C};\widetilde{\boldsymbol{\eta}}_{\mathcal{H}}^{(v)}\right).
\tag{21}\label{eq:21}\]

Here, \(\operatorname{Attn}_{\phi}\) is the single-layer prototype-assisted attention module, with parameters \(\phi\) shared across the two views. The selected hard nodes provide the queries, and the hard nodes and prototypes jointly provide the keys and values. For each selected node \(i\), its query and value are multiplied by \(1+\beta\widetilde{\eta}_i^{(v)}\), where \(\beta=0.6\). All keys and prototype values retain their original scale. The attention output is then combined with the original embedding through a weighted residual update.

\[\mathbf{z}_i^{(v)}=\begin{cases}\operatorname{Norm}\!\left(\mathbf{h}_i^{(v)}+(1+\gamma\widetilde{\eta}_i^{(v)})
\operatorname{Norm}\!\left(\mathbf{T}_i^{(v)}\right)\right), & i\in\mathcal{H},\\[3pt]\mathbf{h}_i^{(v)}, & i\notin\mathcal{H}.
\end{cases}
\tag{22}\label{eq:22}\]

Here, \(\gamma=0.5\) controls how strongly node difficulty weights the refinement branch. Each updated embedding is placed at its original node index. Finally, we fuse the refined embeddings of the two views to obtain \(\mathbf{Z}\).

\[\mathbf{Z}=\operatorname{Norm}\!\left(\alpha\mathbf{Z}^{(1)}+(1-\alpha)\mathbf{Z}^{(2)}\right).
\tag{23}\label{eq:23}\]

Here, \(\alpha\) is the same view fusion coefficient used in Eq. (\ref{eq:8}).

\subsection{Cross-View Instability-Aware Soft Relation Learning}
\label{subsection:3-E}

Matching the same node across the two views provides instance-level supervision for contrastive learning. To leverage the underlying cluster structure, we use nodes’ soft assignment distributions over the spherical prototypes to construct soft co-clustering relations between nodes. These relations provide cluster-level supervision for representation learning. Specifically, we obtain the soft assignment matrix \(\mathbf{Q}\in\mathbb{R}^{N\times K}\) from the fused embedding \(\mathbf{Z}\), where \(Q_{ik}\) denotes the probability that node \(i\) belongs to cluster \(k\). We define the soft co-clustering score between two nodes as the inner product of their soft assignment vectors.

\[R_{ij}=\sum_{k=1}^{K}Q_{ik}Q_{jk}.
\tag{24}\label{eq:24}\]

The score \(R_{ij}\) is larger when the assignment probabilities of both nodes are concentrated on the same cluster. To limit the influence of low-confidence assignments on auxiliary relations, we define the fused assignment confidence of node \(i\) as \(p_i=\max_k Q_{ik}\). The auxiliary relation weight is then given by

\[W_{ij}=\mathbb{I}(i\ne j)\,\mathbb{I}(p_i\ge\xi)\,\mathbb{I}(p_j\ge\xi)\,R_{ij}.
\tag{25}\label{eq:25}\]

Here, \(\mathbb{I}(\cdot)\) is the indicator function, and \(\xi=0.7\) is the confidence threshold for auxiliary relations. A soft co-clustering relation contributes to auxiliary supervision only if it connects two distinct nodes whose fused assignment confidences both meet the threshold. The correspondence between the same node across the two views is handled separately as the primary positive relation in Eq. (\ref{eq:31}).

Even when a node has high fused assignment confidence, its cluster assignment distributions can differ substantially across the two views\cite{lin1991divergence}. To adjust the strength of cluster-level supervision based on this disagreement, we compute soft assignment matrices \(\mathbf{Q}^{(1)}\) and \(\mathbf{Q}^{(2)}\) from the refined view embeddings \(\mathbf{Z}^{(1)}\) and \(\mathbf{Z}^{(2)}\), respectively. Let \(\mathbf{Q}_i^{(v)}\) denote the soft assignment vector of node \(i\) in view \(v\). The mean of the two view-specific distributions is

\[\mathbf{M}_i=\frac{\mathbf{Q}_i^{(1)}+\mathbf{Q}_i^{(2)}}{2}.
\tag{26}\label{eq:26}\]

We measure cross-view assignment disagreement for node \(i\) using the normalized Jensen–Shannon divergence.

\[D_i=\frac{D_{\mathrm{KL}}\!\left(\mathbf{Q}_i^{(1)}\middle\|\mathbf{M}_i\right)
+D_{\mathrm{KL}}\!\left(\mathbf{Q}_i^{(2)}\middle\|\mathbf{M}_i\right)}{2\ln 2}.
\tag{27}\label{eq:27}\]

The KL divergence is computed using natural logarithms, so \(D_i\in[0,1]\). A larger \(D_i\) indicates greater disagreement between the soft assignment distributions of node \(i\) across the two views. We define the cross-view sensitive-node set \(\mathcal{S}\) as

\[\mathcal{S}=\{i:D_i\ge\delta_{\mathrm{JS}}\}.
\tag{28}\label{eq:28}\]

We use \(\delta_{\mathrm{JS}}=0.02\) for all datasets. Because this criterion compares the full soft assignment distributions, it can detect substantial shifts in assignment probabilities even when both views predict the same cluster. The high-confidence conflict set \(\mathcal{F}\) in Eq. (\ref{eq:12}) guides input perturbation and requires both high confidence in the two views and different predicted clusters. The set \(\mathcal{S}\) is defined over all nodes and uses cross-view disagreement in the soft assignments from the refined embeddings to identify pairs whose auxiliary supervision should be weakened.

To reduce the influence of unstable cluster assignments on representation learning, we downweight auxiliary relations involving nodes in \(\mathcal{S}\).

\[\widetilde{W}_{ij}=\begin{cases}\rho W_{ij}, & i\in\mathcal{S}\ \text{or}\ j\in\mathcal{S},\\
W_{ij}, & \text{otherwise}.\end{cases}
\tag{29}\label{eq:29}\]

Here, \(\rho=0.75\) is the weight retention factor. Each affected relation is multiplied by \(\rho\) once, even if both nodes belong to \(\mathcal{S}\). To limit the effect of early fluctuations in soft assignments on relation estimation, we set \(\widetilde{\mathbf{W}}=\mathbf{W}\) for the first 30 training epochs and apply Eq. (\ref{eq:29}) starting at epoch 31. The resulting weights \(\widetilde{W}_{ij}\) are used in the auxiliary soft positive term in Eq. (\ref{eq:31}). The fused soft assignments provide a cluster-level reference, confidence filtering determines which pairs of distinct nodes contribute to auxiliary supervision, and cross-view instability modulates their contribution. The primary positive relation between the same node across views retains unit weight.

\subsection{Objective Function, Prototype Update, and Prediction}
\label{subsection:3-F}

Building on instance-level alignment across views, we use soft co-clustering relations derived from the spherical prototypes to provide cluster-level supervision for pairs of distinct nodes. For node \(i\), we use its embedding \(\mathbf{z}_i^{(1)}\) in the first view as the anchor and its embedding \(\mathbf{z}_i^{(2)}\) in the second view as the primary positive sample. The auxiliary relation weights \(\widetilde{W}_{ij}\) from Eq. (\ref{eq:29}) modulate the positive contributions of pairs of distinct nodes. Since the node embeddings are \(\ell_2\)-normalized, we compute the cross-view similarity as their inner product.

\[s_{ij}=\bigl(\mathbf{z}_i^{(1)}\bigr)^\top\mathbf{z}_j^{(2)}.
\tag{30}\label{eq:30}\]

The per-node contrastive loss is

\[\mathcal{L}_i=-\log\frac{\exp(s_{ii}/\tau)+\lambda_{\mathrm{pos}}\displaystyle\sum_{j\ne i}\widetilde{W}_{ij}\exp(s_{ij}/\tau)
}{\displaystyle\sum_{j=1}^{N}\exp(s_{ij}/\tau)}.
\tag{31}\label{eq:31}\]

The overall training objective is

\[\mathcal{L}=\frac{1}{N}\sum_{i=1}^{N}\mathcal{L}_i.
\tag{32}\label{eq:32}\]

Here, \(\tau>0\) is the contrastive temperature, and \(\lambda_{\mathrm{pos}}\in[0,1]\) controls the contribution of the auxiliary soft positive term. In Eq. (\ref{eq:31}), soft co-clustering relations contribute auxiliary positive supervision by weighting pairs of distinct nodes in the numerator only. The primary positive term has unit weight, and the denominator includes all cross-view candidate pairs for the anchor. Since \(0\le\lambda_{\mathrm{pos}}\widetilde{W}_{ij}\le1\), the numerator is positive and at most equal to the denominator, so \(\mathcal{L}_i\ge0\). Pairs with zero auxiliary weight still contribute to the denominator and can act as false negatives if both nodes belong to the same cluster. We stop gradients through \(\mathbf{Q}\) when constructing the auxiliary relations and use the normalized Jensen–Shannon divergence solely to identify sensitive nodes.

During training, we update the encoder and attention module by backpropagation and the spherical prototypes by exponential moving average (EMA). Let \(\mathbf{z}_i\) denote the embedding of node \(i\) in the fused representation \(\mathbf{Z}\), and let \(Q_{ik}\) denote its soft assignment probability for cluster \(k\). We compute the current direction of cluster \(k\) by taking a weighted sum of all fused node embeddings, using \(Q_{ik}\) as the weight for node \(i\), and normalizing the result.

\[\widehat{\mathbf{u}}_k=\operatorname{Norm}\!\left(\sum_{i=1}^{N} Q_{ik}\mathbf{z}_i\right).
\tag{33}\label{eq:33}\]

We then combine the current cluster direction with the previous prototype using the momentum coefficient \(m\) and normalize the result.

\[\mathbf{u}_k\leftarrow\operatorname{Norm}\!\left(m\mathbf{u}_k+(1-m)\widehat{\mathbf{u}}_k\right).
\tag{34}\label{eq:34}\]

The prototypes are updated every 10 training epochs. The updated prototypes are stored in the shared matrix \(\mathbf{C}\), which continues to provide a cluster-level reference for both views. After training, we predict the cluster of each node from the fused soft assignment matrix \(\mathbf{Q}\).

\[\widehat{y}_i=\arg\max_{1\le k\le K} Q_{ik}.
\tag{35}\label{eq:35}\]

Algorithm \ref{alg:algorithm} details the SPHA training procedure.

\begin{algorithm}[t]
\caption{The overall procedure of SPHA}
\label{alg:algorithm}
\KwIn{Attributed graph \(\mathcal G=(A,X)\); number of clusters \(K\); number of training epochs \(E_{\max}\); hyperparameters.}
\KwOut{Cluster assignments \(\hat y\)}

Initialize prototypes C by K-means and construct two views\;

\For{$e=1$ \KwTo \(E_{\max}\)}{
    Obtain dual-view embeddings $H^{(1)},H^{(2)}$\;
    Construct node sets $\mathcal{B},\mathcal{H},\mathcal{F}$\;
    Refine hard nodes and fuse representations into $Z$\;
    Compute soft assignments $Q,Q^{(1)},Q^{(2)}$\;
    Identify sensitive nodes $\mathcal{S}$ and reweight auxiliary relations\;
    Update network parameters by minimizing Eq.~(\ref{eq:32})\;
    Update prototypes via EMA every 10 epochs\;
    Generate the next perturbed view via Eqs.~(\ref{eq:13})--(\ref{eq:15})\;
}


\Return $\hat{y}_i = \arg\max_k Q_{ik}$\;
\end{algorithm}

\begin{table}[t]
\centering
\caption{Summary of datasets}
\label{tab:datasets}
\begin{tabular}{lcccccc}
\hline
Dataset & 	Type & 	Sample & 	Dimension & 	Edge & 	Class \\
\hline
Cora & Graph & 2708 & 1433 & 5278 & 7 \\
CiteSeer & Graph & 3327 & 3703 & 4614 & 6 \\
AMAP & Graph & 7650 & 745 & 119081 & 8 \\
UAT & Graph & 1190 & 239 & 13599 & 4 \\
EAT & Graph & 399 & 203 & 5994 & 4 \\
Coauthor-CS & Graph & 18333 & 6805 & 81894 & 15 \\
\hline
\end{tabular}
\end{table}


\begin{table}[!t]
\centering
\caption{Hyperparameter settings on six datasets.}
\label{tab:hyperparameter}

\scriptsize
\setlength{\tabcolsep}{3pt}
\renewcommand{\arraystretch}{1.08}

\begin{adjustbox}{max width=\columnwidth}
\begin{tabular}{@{}lcccccc@{}}
\toprule
Parameter & Cora & CiteSeer & AMAP & UAT & EAT & Coauthor-CS \\
\midrule


$\delta$
& 0.06 & 0.06 & 0.07 & 0.07 & 0.07 & 0.08 \\

$c$
& 0.55 & 0.38 & 0.60 & 0.60 & 0.85 & 0.60 \\

$\lambda_{\mathrm{pos}}$
& 0.55 & 0.50 & 0.40 & 0.40 & 0.07 & 0.50 \\

$\sigma_s$
& 0.05 & 0.075 & 0.05 & 0.01 & 0.02 & 0.05 \\

$\sigma_h$
& 0.03 & 0.02 & 0.03 & 0.001 & 0.009 & 0.03 \\


$m$
& 0.95 & 0.90 & 0.90 & 0.70 & 0.60 & 0.65 \\



\bottomrule
\end{tabular}
\end{adjustbox}

\end{table}

\section{Experiments}

\subsection{Datasets}

We evaluate SPHA on six real-world attributed graph datasets, including two citation networks (Cora and CiteSeer)\cite{sen2008collective}, a product co-purchase network (AMAP)\cite{shchur2018pitfalls}, two air transportation networks (UAT and EAT)\cite{ribeiro2017struc2vec}, and a co-authorship network (Coauthor-CS)\cite{shchur2018pitfalls}. Table \ref{tab:datasets} reports the number of nodes, the attribute dimensionality, the number of edges, and the number of classes for each dataset.

\subsection{Experimental Settings}



\begin{table*}[!t]
\centering
\caption{Clustering performance of SPHA and 12 baseline methods on six datasets (mean $\pm$ standard deviation, \%).}
\label{tab:clustering}

\footnotesize
\setlength{\tabcolsep}{2.0pt}
\renewcommand{\arraystretch}{1.18}


\begin{adjustbox}{max width=\textwidth,center}
\begin{tabular}{@{}l*{12}{c}@{}}

\toprule

\multirow{2}{*}{\textbf{Method}}
& \multicolumn{4}{c}{\textbf{Cora}}
& \multicolumn{4}{c}{\textbf{CiteSeer}}
& \multicolumn{4}{c}{\textbf{AMAP}} \\

\cmidrule(lr){2-5}
\cmidrule(lr){6-9}
\cmidrule(lr){10-13}

& ACC & NMI & ARI & F1
& ACC & NMI & ARI & F1
& ACC & NMI & ARI & F1 \\

\midrule

K-means
& \result{37.48}{2.71}
& \result{24.60}{3.43}
& \result{14.38}{1.95}
& \result{33.14}{4.46}
& \result{54.41}{3.17}
& \result{31.22}{3.22}
& \result{28.54}{3.02}
& \result{41.20}{3.53}
& \result{27.22}{0.76}
& \result{13.23}{1.33}
& \result{05.50}{0.44}
& \result{23.96}{0.51} \\

DAEGC
& \result{70.40}{0.36}
& \result{52.80}{0.69}
& \result{49.60}{0.43}
& \result{68.20}{0.57}
& \result{64.54}{1.39}
& \result{36.41}{0.86}
& \result{37.78}{1.24}
& \result{62.20}{1.32}
& \result{75.96}{0.23}
& \result{65.25}{0.45}
& \result{58.12}{0.24}
& \result{69.87}{0.54} \\

GATE
& \result{66.43}{0.99}
& \result{52.20}{0.86}
& \result{43.30}{1.52}
& \result{60.71}{2.05}
& \result{64.02}{0.58}
& \result{39.51}{0.47}
& \result{37.13}{0.99}
& \result{61.74}{0.47}
& \result{52.16}{0.24}
& \result{51.06}{0.75}
& \result{36.38}{0.72}
& \result{49.55}{0.56} \\

MVGRL
& \result{70.47}{3.70}
& \result{55.57}{1.54}
& \result{48.70}{3.94}
& \result{67.15}{1.86}
& \result{62.83}{1.59}
& \result{40.69}{0.93}
& \result{34.18}{1.73}
& \result{59.54}{2.17}
& \result{41.07}{3.12}
& \result{30.28}{3.94}
& \result{18.77}{2.34}
& \result{32.88}{5.50} \\

GDCL
& \result{70.83}{0.47}
& \result{56.60}{0.36}
& \result{48.05}{0.72}
& \result{52.88}{0.97}
& \result{66.39}{0.65}
& \result{39.52}{0.38}
& \result{41.07}{0.96}
& \result{61.12}{0.70}
& \result{43.75}{0.78}
& \result{37.32}{0.28}
& \result{21.57}{0.51}
& \result{38.37}{0.29} \\

ProGCL
& \result{57.13}{1.23}
& \result{41.02}{1.34}
& \result{30.71}{2.70}
& \result{45.68}{1.29}
& \result{65.92}{0.80}
& \result{39.59}{0.39}
& \result{36.16}{1.11}
& \result{57.89}{1.98}
& \result{51.53}{0.38}
& \result{39.56}{0.39}
& \result{34.18}{0.89}
& \result{31.97}{0.44} \\

SCAGC
& \result{60.89}{1.21}
& \result{39.72}{0.72}
& \result{30.95}{1.42}
& \result{59.13}{1.85}
& \result{61.16}{0.72}
& \result{32.83}{1.19}
& \result{31.17}{0.23}
& \result{56.82}{0.43}
& \result{75.25}{0.10}
& \result{67.18}{0.13}
& \result{56.86}{0.23}
& \result{72.77}{0.16} \\

HSAN
& \secondresult{77.07}{1.56}
& \bestresult{59.21}{1.03}
& \result{57.52}{2.70}
& \result{75.11}{1.40}
& \result{71.15}{0.80}
& \result{45.06}{0.74}
& \result{47.05}{1.12}
& \result{63.01}{1.79}
& \result{77.02}{0.33}
& \result{67.21}{0.33}
& \result{58.01}{0.48}
& \result{72.03}{0.46} \\

VGMGC
& \result{73.60}{2.78}
& \result{57.20}{1.52}
& \result{53.50}{2.24}
& \result{71.60}{3.68}
& \result{69.90}{1.98}
& \result{44.10}{2.22}
& \result{46.50}{0.70}
& \result{65.20}{0.72}
& \secondresult{78.50}{0.31}
& \result{66.80}{0.08}
& \result{58.40}{0.09}
& \bestresult{76.90}{0.53} \\

MAGI
& \result{73.52}{0.62}
& \result{57.05}{0.90}
& \result{52.24}{1.26}
& \result{72.13}{0.50}
& \result{70.13}{0.35}
& \result{44.41}{0.55}
& \result{46.11}{0.42}
& \result{65.11}{0.34}
& \result{77.85}{2.05}
& \bestresult{68.86}{2.04}
& \secondresult{60.62}{2.91}
& \result{72.20}{0.82} \\

DCGC
& \result{75.41}{1.69}
& \result{56.55}{2.00}
& \result{53.61}{1.94}
& \result{72.15}{3.12}
& \result{71.36}{0.30}
& \secondresult{46.25}{0.48}
& \result{47.75}{0.55}
& \secondresult{66.04}{0.94}
& \result{70.01}{4.28}
& \result{59.78}{4.34}
& \result{48.95}{5.27}
& \result{65.74}{2.56} \\

MSCH
& \result{76.14}{1.10}
& \result{56.73}{0.60}
& \result{54.30}{1.79}
& \result{74.65}{2.56}
& \bestresult{72.44}{0.30}
& \bestresult{46.31}{0.64}
& \bestresult{48.63}{0.59}
& \result{62.92}{0.65}
& \result{77.86}{0.55}
& \secondresult{68.11}{0.67}
& \result{59.10}{0.91}
& \result{72.29}{0.52} \\

\midrule

\textbf{SPHA}
& \bestresult{78.42}{0.22}
& \secondresult{58.48}{0.34}
& \bestresult{57.79}{0.33}
& \bestresult{76.97}{0.27}
& \secondresult{71.64}{0.13}
& \result{44.70}{0.10}
& \secondresult{47.80}{0.16}
& \bestresult{66.12}{0.24}
& \bestresult{79.30}{0.02}
& \result{67.84}{0.04}
& \bestresult{61.62}{0.04}
& \secondresult{73.01}{0.02} \\

\bottomrule

\end{tabular}
\end{adjustbox}

\par\vspace{5pt}


\begin{adjustbox}{max width=\textwidth,center}
\begin{tabular}{@{}l*{12}{c}@{}}

\toprule

\multirow{2}{*}{\textbf{Method}}
& \multicolumn{4}{c}{\textbf{UAT}}
& \multicolumn{4}{c}{\textbf{EAT}}
& \multicolumn{4}{c}{\textbf{Coauthor-CS}} \\

\cmidrule(lr){2-5}
\cmidrule(lr){6-9}
\cmidrule(lr){10-13}

& ACC & NMI & ARI & F1
& ACC & NMI & ARI & F1
& ACC & NMI & ARI & F1 \\

\midrule

K-means
& \result{42.47}{0.15}
& \result{22.39}{0.69}
& \result{15.71}{0.76}
& \result{36.12}{0.22}
& \result{32.23}{0.56}
& \result{11.02}{1.21}
& \result{02.20}{0.40}
& \result{23.49}{0.92}
& \result{34.84}{2.79}
& \result{34.14}{1.88}
& \result{04.75}{1.66}
& \result{20.94}{2.50} \\

DAEGC
& \result{52.29}{0.49}
& \result{21.33}{0.44}
& \result{20.50}{0.51}
& \result{50.33}{0.64}
& \result{36.89}{0.00}
& \result{05.57}{1.21}
& \result{05.03}{0.50}
& \result{34.72}{0.07}
& \result{68.38}{3.00}
& \result{69.26}{1.19}
& \secondresult{63.64}{3.81}
& \result{57.19}{3.51} \\

GATE
& \result{48.99}{0.69}
& \result{19.16}{1.33}
& \result{14.74}{1.58}
& \result{45.77}{1.19}
& \result{33.08}{0.15}
& \result{7.70}{0.21}
& \result{3.00}{0.20}
& \result{25.66}{0.19}
& \result{55.53}{2.15}
& \result{61.47}{0.81}
& \result{39.47}{2.38}
& \result{42.14}{1.92} \\

MVGRL
& \result{44.16}{1.38}
& \result{21.53}{0.94}
& \result{17.12}{1.46}
& \result{39.44}{2.19}
& \result{32.88}{0.71}
& \result{11.72}{1.08}
& \result{4.68}{1.30}
& \result{25.35}{0.75}
& \result{51.97}{7.66}
& \result{59.01}{6.65}
& \result{36.14}{12.00}
& \result{39.14}{8.15} \\

GDCL
& \result{48.70}{0.06}
& \result{25.10}{0.01}
& \result{21.76}{0.01}
& \result{45.69}{0.08}
& \result{33.46}{0.18}
& \result{13.22}{0.33}
& \result{4.31}{0.29}
& \result{25.02}{0.21}
& \result{24.35}{4.29}
& \result{5.46}{11.44}
& \result{1.68}{4.60}
& \result{3.85}{2.75} \\

ProGCL
& \result{45.38}{0.58}
& \result{22.04}{2.23}
& \result{14.74}{1.99}
& \result{39.30}{1.82}
& \result{43.36}{0.87}
& \result{23.93}{0.45}
& \result{15.03}{0.98}
& \result{42.54}{0.45}
& \multicolumn{4}{c}{\textsc{OOM}} \\

SCAGC
& \result{50.75}{0.64}
& \result{23.60}{1.78}
& \result{23.33}{0.32}
& \result{47.07}{0.73}
& \result{44.61}{1.57}
& \result{7.32}{1.97}
& \result{11.33}{1.47}
& \result{44.14}{0.24}
& \multicolumn{4}{c}{\textsc{OOM}} \\

HSAN
& \result{56.04}{0.67}
& \result{26.99}{2.11}
& \result{25.22}{1.96}
& \result{54.20}{1.84}
& \result{56.69}{0.34}
& \result{33.25}{0.44}
& \result{26.85}{0.59}
& \secondresult{57.26}{0.28}
& \multicolumn{4}{c}{\textsc{OOM}} \\

VGMGC
& \result{45.87}{3.38}
& \result{18.01}{3.33}
& \result{14.99}{3.36}
& \result{41.06}{3.55}
& \result{41.50}{1.63}
& \result{18.51}{2.66}
& \result{13.65}{2.45}
& \result{32.92}{3.25}
& \multicolumn{4}{c}{\textsc{OOM}} \\

MAGI
& \result{43.62}{0.25}
& \result{11.19}{0.40}
& \result{10.49}{0.47}
& \result{40.50}{0.33}
& \result{35.46}{1.34}
& \result{6.45}{0.96}
& \result{3.71}{0.89}
& \result{29.59}{1.49}
& \secondresult{72.81}{2.74}
& \bestresult{75.79}{1.06}
& \result{63.21}{3.39}
& \bestresult{71.31}{3.27} \\

DCGC
& \result{45.15}{1.48}
& \result{21.93}{2.28}
& \result{11.40}{3.31}
& \result{44.26}{2.26}
& \result{35.49}{2.57}
& \result{13.02}{2.45}
& \result{7.78}{3.18}
& \result{27.88}{2.66}
& \result{64.37}{10.09}
& \result{69.34}{7.69}
& \result{56.95}{12.31}
& \result{45.06}{13.65} \\

MSCH
& \secondresult{58.97}{1.01}
& \secondresult{28.06}{1.48}
& \secondresult{25.53}{1.73}
& \secondresult{56.84}{1.15}
& \bestresult{58.40}{0.22}
& \secondresult{34.59}{0.16}
& \secondresult{28.18}{0.13}
& \bestresult{58.52}{0.29}
& \result{39.27}{5.73}
& \result{42.34}{5.09}
& \result{25.16}{9.12}
& \result{19.95}{3.09} \\

\midrule

\textbf{SPHA}
& \bestresult{60.66}{0.39}
& \bestresult{28.91}{0.41}
& \bestresult{27.76}{0.40}
& \bestresult{57.09}{0.51}
& \secondresult{56.77}{0.94}
& \bestresult{34.92}{1.43}
& \bestresult{30.91}{0.77}
& \result{51.26}{2.20}
& \bestresult{76.72}{0.11}
& \secondresult{74.03}{0.22}
& \bestresult{66.73}{0.01}
& \secondresult{69.59}{0.52} \\

\bottomrule

\end{tabular}
\end{adjustbox}

\vspace{3pt}

\parbox{\textwidth}{\footnotesize
\emph{Note:} Bold and underlined mean values indicate the
best and second-best results, respectively. OOM indicates
that results could not be obtained due to insufficient GPU
memory on the experimental hardware.
}

\end{table*}


\subsubsection{Training setup}

All experiments were conducted on a single NVIDIA RTX 5000 Ada Generation GPU (32 GB) using Python 3.11.6, PyTorch 2.11.0, and CUDA 12.6. SPHA was trained for 300 epochs using Adam \cite{kingma2015adam}, with spherical prototypes updated via EMA every 10 epochs.

\subsubsection{Baselines and hyperparameter settings}

We use baseline results from the original papers where available. For the remaining datasets, we reproduce the results using publicly available code and recommended configurations, with dataset-specific hyperparameter tuning. Ground-truth labels are used only for evaluation. The remaining hyperparameters are listed in Table \ref{tab:hyperparameter}.
In the order Cora, CiteSeer, AMAP, UAT, EAT, and Coauthor-CS, the learning rates are \((10,4,1,10,5,10)\times10^{-5}\), and the contrastive temperatures \(\tau\) are \(0.5, 0.5, 0.7, 0.8, 0.7,\) and \(0.5\). In the same order, the encoder dimension pairs (hidden-layer dimension, output embedding dimension) are \([3000,504]\), \([2500,768]\), \([3000,768]\), \([800,384]\), \([750,384]\), and \([2500,768]\). The prototype assignment temperature \(T_p\) is \(0.05\) for Coauthor-CS and \(0.10\) for all other datasets. Across all datasets, we set \(\gamma=0.5\), \(\delta_{\mathrm{JS}}=0.02\), \(\xi=0.7\), and \(\rho=0.75\).
For Cora, CiteSeer, and Coauthor-CS, we use PCA to retain 500, 400, and 500 dimensions, respectively, followed by two Laplacian filtering steps. For AMAP, UAT, and EAT, we apply three, six, and six Laplacian filtering steps, respectively, directly to the original node attributes.

\subsubsection{Evaluation Metrics}
We evaluate clustering performance using clustering accuracy (ACC)\cite{liu2022deep}, normalized mutual information (NMI)\cite{strehl2002cluster}, the adjusted Rand index (ARI)\cite{hubert1985comparing}, and the macro-averaged F1 score (F1)\cite{liu2022deep}. Before computing ACC and F1, we use the Hungarian algorithm as implemented in munkres to optimally match the predicted cluster labels to the ground-truth class labels. NMI and ARI are computed on the original partitions before label matching, with arithmetic-mean normalization used for NMI. All four metrics are computed using scikit-learn and reported as percentages.

\subsection{Clustering Performance Comparison}

Table \ref{tab:clustering} compares SPHA with 12 baseline methods across six datasets. SPHA achieves the best result in 14 of the 24 dataset–metric comparisons. On Cora, SPHA achieves an ACC of 78.42\%, an ARI of 57.79\%, and an F1 score of 76.97\%, exceeding the best baseline score for each metric by 1.35, 0.27, and 1.86 percentage points, respectively. Its NMI is slightly below that of HSAN. On CiteSeer, SPHA achieves the highest F1 score at 66.12\% by a narrow margin and ranks second on both ACC and ARI. These results show that its gains on citation networks vary by metric.

On AMAP, SPHA achieves an ACC of 79.30\% and an ARI of 61.62\%, improving on the corresponding best baseline scores by 0.80 and 1.00 percentage points, respectively. Its NMI is lower than MAGI’s, and its F1 score is lower than VGMGC’s. On UAT, SPHA ranks first on all four metrics, improving ACC, NMI, ARI, and F1 over the corresponding best baseline scores by 1.69, 0.85, 2.23, and 0.25 percentage points, respectively. On EAT, SPHA achieves an NMI of 34.92\% and an ARI of 30.91\%, improving on the best baseline scores by 0.33 and 2.73 percentage points, respectively. MSCH achieves higher ACC and F1 scores on this dataset. The EAT results illustrate that better agreement between the predicted and ground-truth partitions, as measured by NMI and ARI, can coexist with lower accuracy after label matching and lower macro-averaged F1.

On Coauthor-CS, the largest dataset, SPHA achieves an ACC of 76.72\% and an ARI of 66.73\%, exceeding the corresponding best reported baseline scores by 3.91 and 3.09 percentage points, respectively. MAGI achieves higher NMI and F1 scores. Overall, the gains vary across datasets and metrics and are consistent with SPHA’s design rationale of using cluster-level guidance to refine hard-node embeddings and reduce the influence of unreliable auxiliary relations. The ablation experiments examine the contribution of each mechanism.



\begin{figure}[!t]
    \centering

    \begin{minipage}[b]{0.49\columnwidth}
        \centering
        \includegraphics[width=\linewidth]{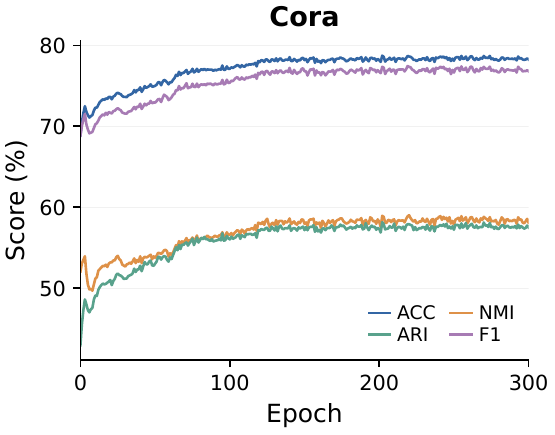}
    \end{minipage}
    \hfill
    \begin{minipage}[b]{0.49\columnwidth}
        \centering
        \includegraphics[width=\linewidth]{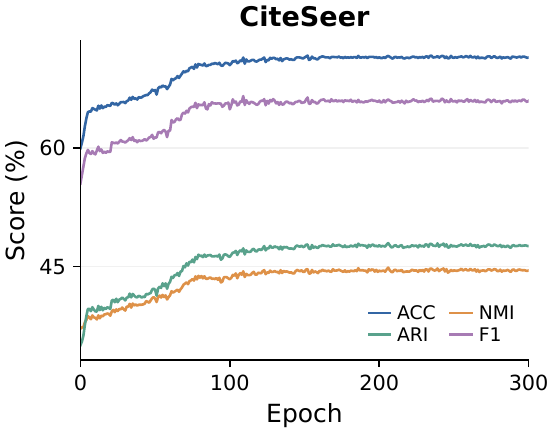}
    \end{minipage}

    \par\vspace{5pt}

    \begin{minipage}[b]{0.49\columnwidth}
        \centering
        \includegraphics[width=\linewidth]{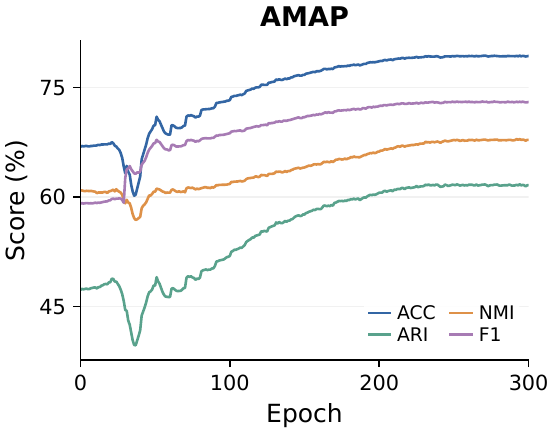}
    \end{minipage}
    \hfill
    \begin{minipage}[b]{0.49\columnwidth}
        \centering
        \includegraphics[width=\linewidth]{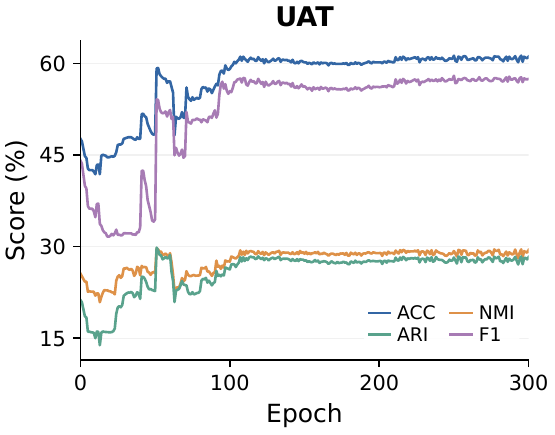}
    \end{minipage}

    \par\vspace{5pt}

    \begin{minipage}[b]{0.49\columnwidth}
        \centering
        \includegraphics[width=\linewidth]{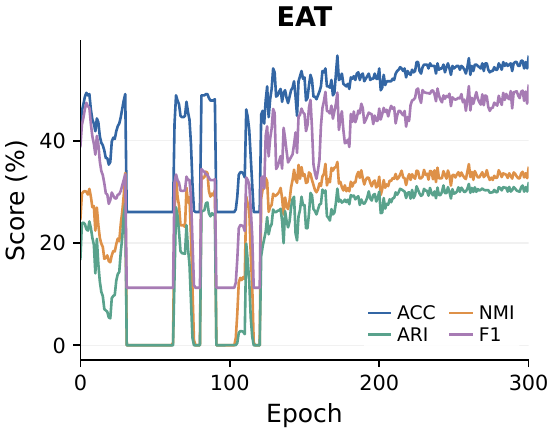}
    \end{minipage}
    \hfill
    \begin{minipage}[b]{0.49\columnwidth}
        \centering
        \includegraphics[width=\linewidth]{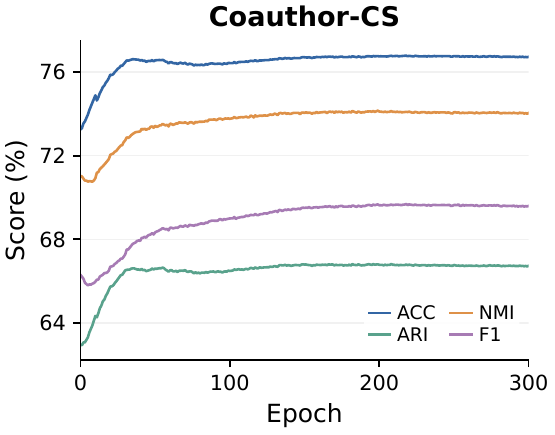}
    \end{minipage}

    \caption{Convergence curves of SPHA on six datasets, showing ACC, NMI, ARI, and F1 over training epochs.}
    \label{fig:convergence}
\end{figure}

\subsection{Convergence Analysis}
To examine SPHA’s training dynamics and convergence behavior, we track all four evaluation metrics throughout training on each dataset. As shown in Fig. \ref{fig:convergence}, clustering performance generally improves on most datasets and stabilizes in later epochs. On Cora and CiteSeer, the metrics improve early and then gradually stabilize. On Coauthor-CS, performance improves from an already high starting point and fluctuates only slightly in later epochs. On AMAP, the metrics improve more slowly, generally rising after some initial variation before leveling off. These trends indicate that some datasets require more training epochs to reach stable clustering performance.

On UAT, performance initially declines, then gradually recovers and surpasses its starting level. Training is less stable on EAT, where performance declines midway through training and partially recovers in later epochs, with some small fluctuations remaining. Overall, SPHA gradually improves clustering performance and reaches relatively stable results on most datasets. The fluctuations on EAT indicate room for improvement in optimization stability.








\begin{figure}[!t]
    \centering
    \includegraphics[width=\columnwidth]{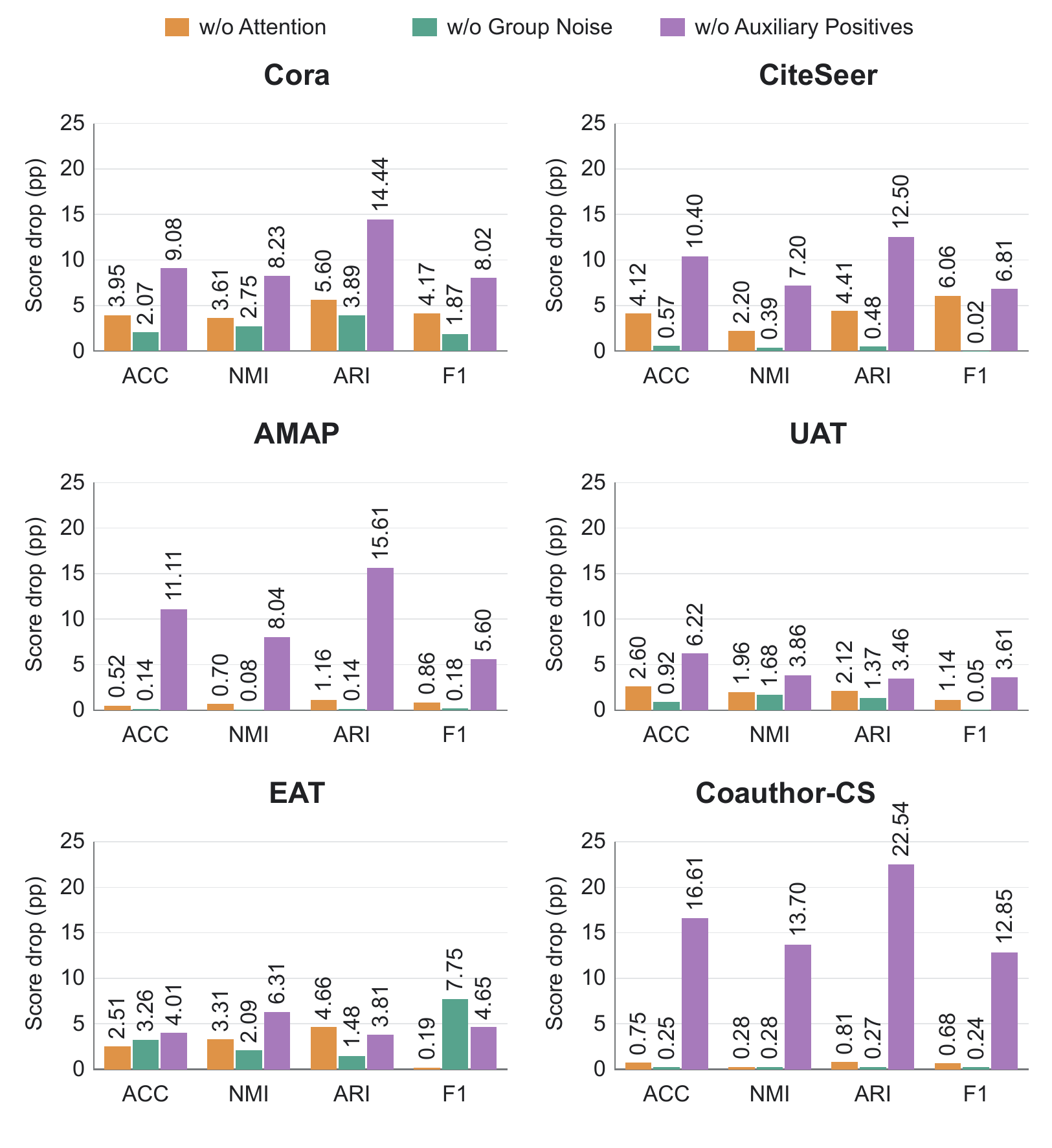}
    \caption{Ablation results for SPHA on six datasets. Each bar shows the full model’s score minus the corresponding ablation score, in percentage points.}
    \label{fig:ablation}
\end{figure}
\begin{figure}[!t]
    \centering
    \includegraphics[width=\columnwidth]{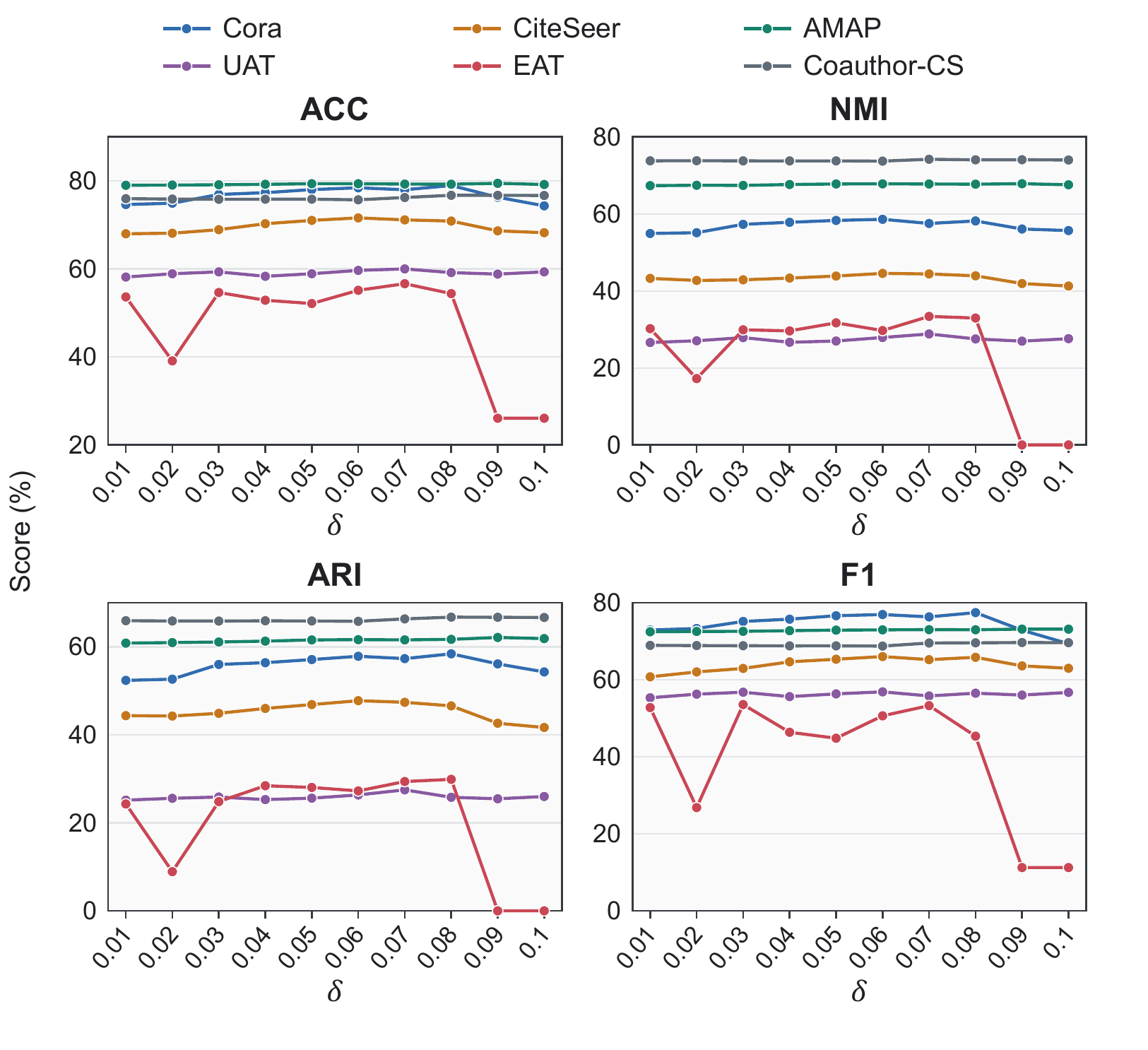}
    \caption{Effect of the angular margin threshold \(\delta\) on clustering performance.}
    \label{fig:parameter_delta}
\end{figure}
\begin{figure}[!t]
    \centering
    \includegraphics[width=\columnwidth]{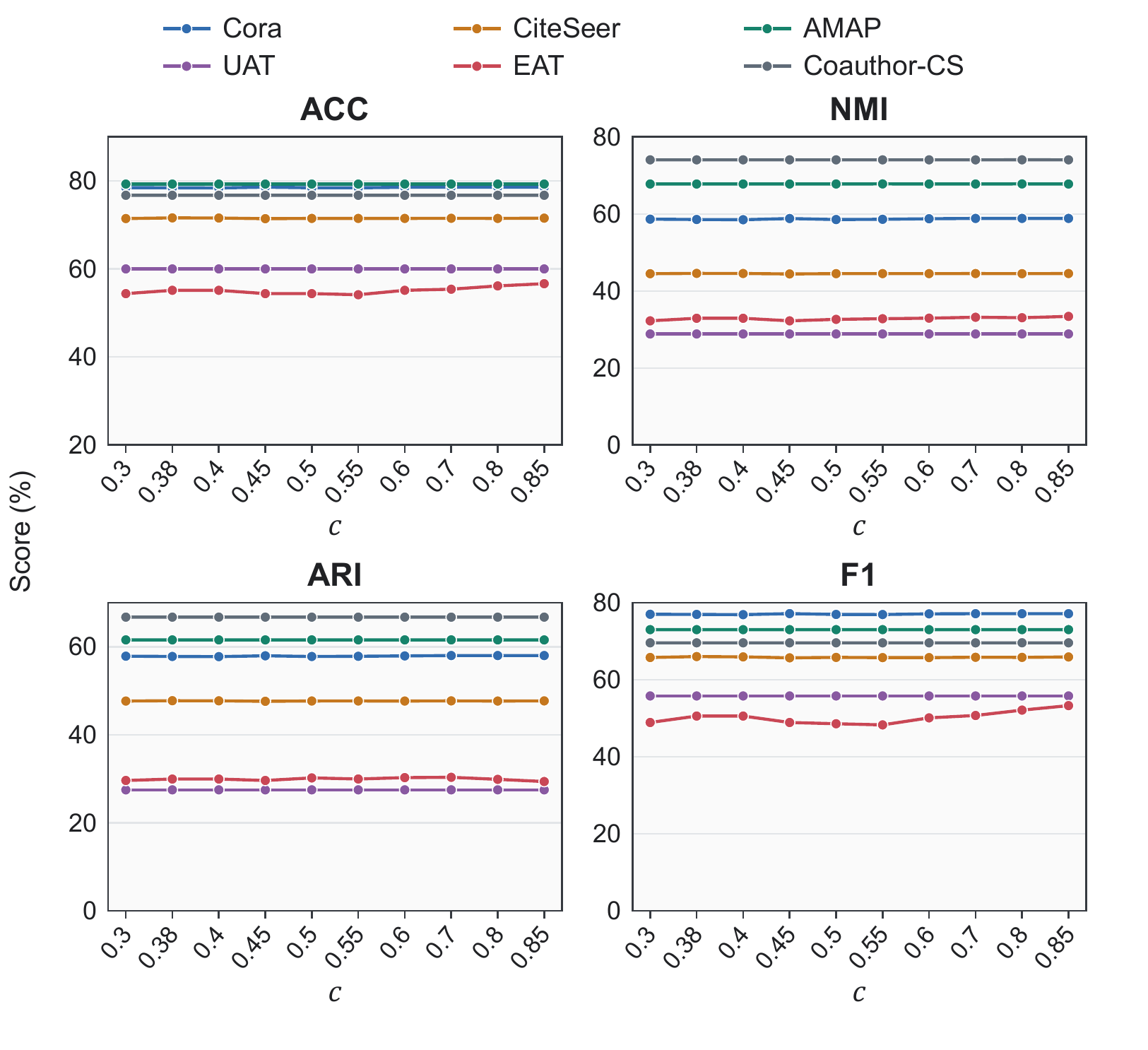}
    \caption{Effect of the conflict confidence threshold \(c\) on clustering performance.}
    \label{fig:parameter_c}
\end{figure}
\begin{figure}[!t]
    \centering
    \includegraphics[width=\columnwidth]{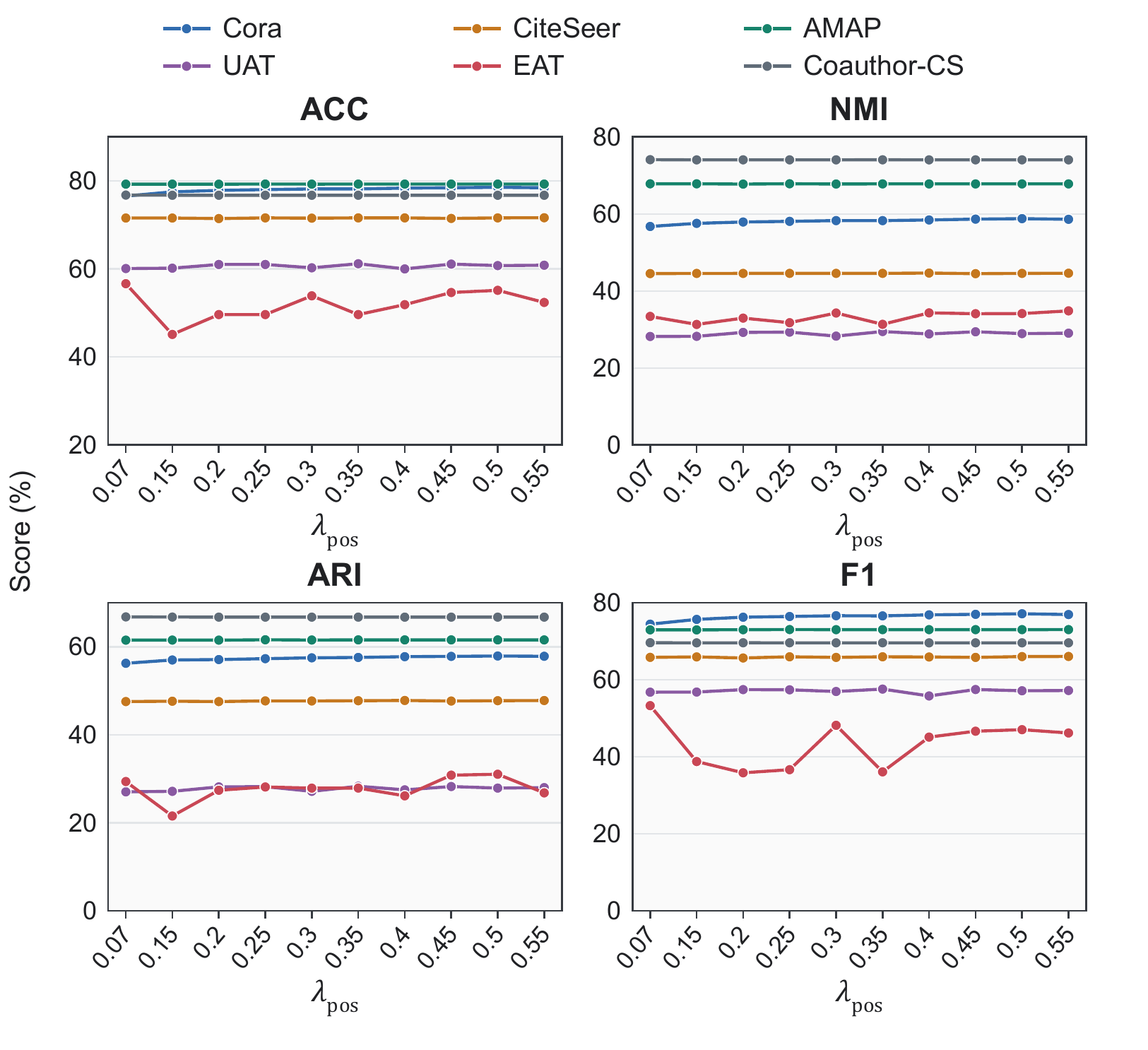}
    \caption{Effect of the auxiliary relation weight \(\lambda_{\mathrm{pos}}\) on clustering performance.}
    \label{fig:hyperparameter_lambda}
\end{figure}
\begin{figure*}[t]
    \centering
    \includegraphics[width=\textwidth]{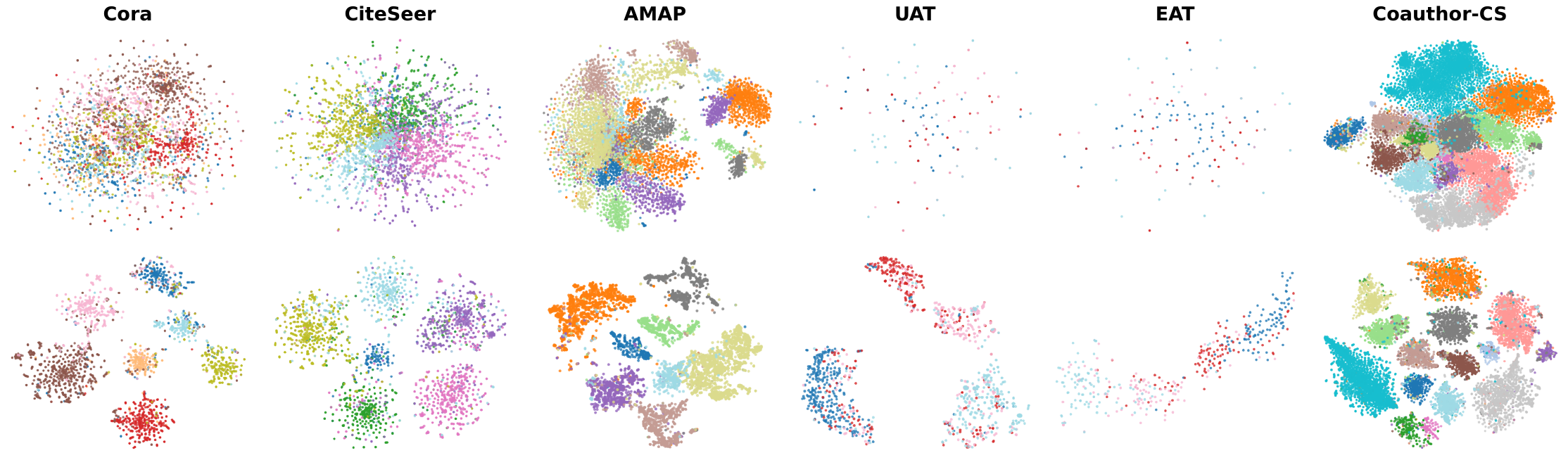}
    \caption{t-SNE visualizations of original node attributes and SPHA’s fused embeddings. The first row shows the original attributes, and the second row shows the fused embeddings after training. Colors indicate ground-truth classes.}
    \label{fig:tsne}
\end{figure*}

\subsection{Module Ablation Analysis}
To assess the contribution of each component to clustering performance, we remove prototype-assisted attention, dynamic noise grouping, and the auxiliary soft positive term in Eq. (\ref{eq:31}), one at a time, and compare each variant with the full model. As shown in Fig. \ref{fig:ablation}, the full model outperforms all ablated variants on all four metrics across the six datasets. The relative contributions of the components vary by dataset and metric.

Removing prototype-assisted attention reduces ARI on Cora by 5.60 percentage points, F1 on CiteSeer by 6.06 percentage points, and ARI on EAT by 4.66 percentage points. The drops across all four metrics are at most 1.17 percentage points on AMAP and 0.81 percentage points on Coauthor-CS. These results suggest that selective representation refinement using prototype context yields greater benefits on Cora, CiteSeer, and EAT.

Removing dynamic noise grouping reduces ACC and F1 on EAT by 3.26 and 7.75 percentage points, respectively, and ARI on Cora by 3.89 percentage points. On CiteSeer, AMAP, and Coauthor-CS, all four metrics decrease by less than 0.60 percentage points. On EAT, this ablation produces the largest F1 drop of the three variants, indicating that adjusting perturbation strength by node group is particularly important for F1 on this dataset.

Removing the entire auxiliary soft positive term from the numerator of Eq. (\ref{eq:31}) leaves only the primary positive term for the same node across views. The denominator still includes all cross-view candidate pairs. This variant scores below the full model on all four metrics across the six datasets, with ARI dropping by 22.54, 15.61, and 14.44 percentage points on Coauthor-CS, AMAP, and Cora, respectively. On the five datasets other than EAT, it scores below both other ablated variants on every metric. On EAT, removing prototype-assisted attention causes the largest ARI drop, and removing dynamic noise grouping causes the largest F1 drop. Overall, the results indicate that auxiliary soft positive relations derived from spherical prototypes, filtered by assignment confidence, and weighted according to cross-view instability provide effective cluster-level guidance for instance-level alignment across views. The performance differences from this ablation reflect the contribution of the auxiliary soft positive term as a whole.

\subsection{Hyperparameter Sensitivity Analysis}

We evaluate SPHA’s sensitivity to three key hyperparameters: the angular margin threshold \(\delta\), the conflict confidence threshold \(c\), and the auxiliary relation weight \(\lambda_{\mathrm{pos}}\). We vary one hyperparameter at a time and keep the others fixed at the dataset-specific settings in Table 3. Figs. ~\ref{fig:parameter_delta}--\ref{fig:hyperparameter_lambda} show the results for all four metrics across the six datasets.

\subsubsection{Angular margin threshold \(\delta\)}
We evaluate \(\delta\in\{0.01,0.02,\ldots,0.10\}\). This threshold determines the size of the fused boundary-node set, which affects noise grouping and the number of nodes selected for attention refinement. On Cora, ACC, ARI, and F1 peak at \(\delta=0.08\), while NMI peaks at \(0.06\). All four metrics peak at \(0.06\) on CiteSeer and at \(0.09\) on AMAP. On UAT, ACC, NMI, and ARI peak at \(0.07\), while F1 peaks at \(0.06\). Performance on Coauthor-CS is similar across values from \(0.08\) to \(0.10\). EAT is more sensitive to this threshold. Increasing \(\delta\) from \(0.07\) to \(0.09\) reduces ACC from 56.64\% to 26.07\%, and both NMI and ARI fall to zero. On EAT, expanding the set of selected nodes can therefore substantially degrade clustering performance.

\subsubsection{Conflict confidence threshold \(c\)}
We evaluate \(c\in\{0.30,0.38,0.40,0.45,0.50,0.55,0.60,0.70,0.80,0.85\}\). This threshold determines the minimum confidence required in both views for a node with conflicting predictions to enter the high-confidence conflict set. Across the tested values, all four metrics remain constant on UAT, and each metric varies by less than 0.35 percentage points on Cora, CiteSeer, AMAP, and Coauthor-CS. EAT shows greater variation. Its ACC, NMI, and F1 peak at \(c=0.85\), while ARI peaks at \(c=0.70\). Stricter confidence filtering thus benefits several metrics on EAT.

\subsubsection{Auxiliary relation weight \(\lambda_{\mathrm{pos}}\)}
We evaluate \(\lambda_{\mathrm{pos}}\in\{0.07,0.15,0.20,0.25,0.30,0.35,0.40,0.45,0.50,0.55\}\). This weight controls the contribution of the auxiliary soft positive term to the contrastive objective. On Cora, all four metrics generally improve as the weight increases, peak at \(0.50\), and decline slightly at \(0.55\). Performance remains relatively stable on CiteSeer, AMAP, and Coauthor-CS. The trends on UAT and EAT are nonmonotonic. On UAT, all four metrics peak at \(0.35\). On EAT, ACC and F1 peak at \(0.07\), while NMI and ARI peak at \(0.55\) and \(0.50\), respectively. The effect of the auxiliary relation weight therefore depends on both the dataset and the evaluation metric.

\subsection{Computational Complexity Analysis}
Let \(N\), \(K\), \(d\), and \(M\) denote the number of nodes, the number of clusters, the embedding dimension, and the number of difficult nodes selected for attention, respectively. Beyond the base encoder, SPHA’s main computational costs arise from prototype comparisons, selective attention, and soft relation learning. Computing angular distances and soft assignments between nodes and prototypes requires \(O(NKd)\) time. Attention between difficult nodes and the combined set of difficult nodes and prototypes requires \(O(M(M+K)d)\) time. Computing cross-view similarities across all nodes and constructing auxiliary relations require \(O(N^2d)\) and \(O(N^2K)\) time, respectively. Here, \(M=|\mathcal B|\) varies with node membership states and the angular gap threshold, so the attention cost adjusts accordingly. Selective refinement reduces computation compared with attention over all nodes. However, all-node relation learning retains quadratic complexity, and explicitly storing the associated matrices requires \(O(N^2)\) space, posing a major limitation when scaling the method to larger graphs.

\subsection{t-SNE Visualization}
 As shown in Fig. \ref{fig:tsne}, we use t-SNE\cite{vandermaaten2008tsne} to compare the original node attributes with the fused embeddings obtained after training. On Cora, CiteSeer, AMAP, and Coauthor-CS, nodes from the same class form more distinct groups after training, with reduced overlap between classes. The distributions on EAT and UAT also change, although class mixing and dispersion remain. These results suggest that SPHA improves the class structure of node representations, with the extent of improvement varying across datasets.

\section{Conclusion}
We propose SPHA, a spherical prototype-guided, hard-node-aware graph clustering method that characterizes node difficulty in terms of boundary ambiguity and cross-view instability. Using shared spherical prototypes as a reference, SPHA feeds node membership states back into attribute augmentation, enriches discriminative information for difficult nodes through dual-view selection and prototype-assisted attention, and reduces the influence of unstable auxiliary relations on training. Experiments on six real-world attributed graph datasets demonstrate that these mechanisms work together to achieve competitive clustering performance across diverse graph settings.

Despite its competitive clustering performance, SPHA has several limitations. Node selection relies on predefined thresholds, with sensitivity varying across datasets. The convergence fluctuations on EAT and performance degradation under certain parameter settings also indicate room for improvement in training stability. Moreover, all-node relation computation incurs quadratic computational and memory costs, limiting scalability to larger graphs. Future work will explore adaptive node selection, more stable feedback mechanisms, and efficient relation learning to improve the method’s applicability and scalability.

\section*{Acknowledgment}


\bibliographystyle{IEEEtran}
\bibliography{cite/references}


\makeatletter
\def\@IEEEBIOskipN{3pt}

\patchcmd{\IEEEbiography}
    {\vskip \@IEEEBIOskipN plus 1fil minus 0\baselineskip}
    {\vskip \@IEEEBIOskipN}
    {}
    {\PackageWarning{Biography}{Patch failed}}
\makeatother

\raggedbottom

\end{document}